\documentclass{esannV2}
\usepackage{xurl}
\usepackage[dvips]{graphicx}
\usepackage[latin1]{inputenc}
\usepackage{amssymb,amsmath,array}
\usepackage{bm}
\usepackage{booktabs}
\usepackage{multirow}
\usepackage{xcolor}
\newcommand{\tens}[1]{\underline{\bm{#1}}}

\usepackage[backend=biber, style=numeric-comp, sorting=none,
  maxbibnames=2, minbibnames=1, giveninits=true,
  doi=false, url=false, isbn=false, eprint=false]{biblatex}
\AtEveryBibitem{%
  \clearfield{pages}\clearfield{month}\clearfield{note}%
  \ifentrytype{inproceedings}{\clearfield{volume}\clearlist{publisher}}{}}
\renewbibmacro{in:}{}
\begin{document}
\title{Three at a Time, in Linear Time: Trimodal Attention from the Kernelizable MLSVD}

\author{Tom Lijding and Kim Batselier
%
\thanks{This publication is part of the project Sustainable Learning for
AI from Noisy Large-Scale Data (project number VI.Vidi.213.017),
which is financed by the Dutch Research Council (NWO).}
%
\vspace{.3cm}\\
%
Delft University of Technology - Delft Center for Systems and Control \\
Mekelweg 2, 2628 CD Delft - The Netherlands
}
\maketitle


\begin{abstract}
A conventional trilinear extension of the attention score matrix couples one token from each of three modalities (e.g. vision, language, audio) but scales $\mathcal{O}(N^3)$ in memory and compute with sequence length $N$. From the kernelizable multilinear SVD we derive a trimodal attention block that scales linearly in $N$ in compute and memory: on 24\,GiB it handles
$24\times$ longer sequences than the explicit score tensor, and it needs
$\approx 7\times$ fewer FLOPs than pairwise attention when $N{=}500$ and
$\approx48\times$ fewer when $N{=}4000$. Our block represents trilinear interactions in all three streams: it learns a synthetic trilinear target in one layer with 93.5\% accuracy, where a single cross-attention layer scores 50.2\%. On CMU-MOSEI sentiment analysis the block matches MulT, but so does MulT without its fusion stage, which leaves open which real-world tasks actually require higher-order fusion.
\end{abstract}

\section{Introduction}
\label{sec:intro}

Many applications combine three or more modalities, from CT, PET and X-ray
in medical imaging to vision, language and action in robotics. Multimodal
transformers fuse them through scores that compare two tokens at a time by either concatenating the token sequences or by cross-attending between pairs
of encoders~\cite{tsai2019multimodal,nagrani2021attention}. A three-way
effect, one whose sign depends jointly on all three inputs, cannot be captured by any single pairwise score and must be assembled across layers. A trilinear score that compares one token from
each modality at once is the natural alternative, but with $N$ tokens per
modality its score tensor has $N^3$ entries.

Existing work therefore gives up one of three advantages: token-level outputs, a score that can represent effects trilinear in all modalities, or a cost linear in $N$. Tensor
fusion~\cite{zadeh2017tensor} and its low-rank
factorisation~\cite{liu2018efficient} model three-way effects directly,
but on one pooled vector per modality. TensorFormer~\cite{sun2023tensorformer} materialises a rank-one $N^3$ score tensor and returns one vector per modality. Two-simplicial attention
restricts the scored triples to learned extra tokens that summarise the sequence through ordinary attention~\cite{clift2020logic}, or to
sliding windows~\cite{roy2025fast}. MMT~\cite{tang2022mmt} is linear in
$N$ through a tensor-ring factorisation, but every cross-modal path is quadratic in its
source modality and thus the output does not change sign when the modality sign is negated. MMT therefore cannot
represent a target trilinear in all three. Inspired by Primal-Attention~\cite{chen2023primal}, which evaluates attention
through the primal of a kernel SVD at a cost linear rather than quadratic in
$N$, we derive a trimodal block from the primal-dual formulation of the
kernelizable multilinear SVD (KMLSVD)~\cite{wesel2024kernelizable}. Evaluated
in the primal, our block keeps all three advantages:
token-level outputs, a trilinear score, and a cost linear in $N$.


\paragraph{Contributions.}
(i) A trimodal primal attention block whose compute and memory cost is
linear in $N$. (ii) Sufficient conditions for our block to represent
three-way interactions. (iii) TriParity, a synthetic task that controls
the order of interaction between three streams, on which our block learns
the three-way target in one layer. (iv) A drop-in comparison with the
cross-modal stage of MulT on CMU-MOSEI, where our block matches MulT at
about $9\times$ less fusion-stage memory when $N{=}500$.

\section{Method}
\label{sec:method}
\paragraph{Preliminaries.}
Tensors are underlined bold capitals, matrices and vectors bold;
$\bm{X}_{(d)}$ is the mode-$d$ unfolding, $\times_d$ the mode-$d$ product,
and $\otimes$, $\odot$ the Kronecker and Hadamard products \cite{kolda2009tensor}. Attention
scores $\bm{Q}\bm{K}^{\top}$~\cite{vaswani2017attention} form an
asymmetric kernel matrix with two distinct feature maps;
\textcite{chen2023primal} show that attention is the dual of a kernel SVD
whose primal formulation costs
$\mathcal{O}(NMR)$ instead of $\mathcal{O}(N^2 M)$.
\textcite{wesel2024kernelizable} give the analogous primal-dual formulation for the
MLSVD~\cite{delathauwer2000multilinear}: for feature matrices
$\bm{\Phi}_d \in \mathbb{R}^{N_d \times M}$ of modality $d \in \{1,2,3\}$ and a compatibility tensor
$\tens{C} \in \mathbb{R}^{M \times M \times M}$, the dual formulation is the MLSVD of
the kernel tensor
\begin{equation}
  \tens{K}_{ijk} := \underbrace{\bigl(\tens{C} \times_1 \bm{\Phi}_1 \times_2 \bm{\Phi}_2
    \times_3 \bm{\Phi}_3\bigr)_{ijk}}_{{\text{Feature maps}}} = \underbrace{\left(\tens S \times_1 \bm{U}_1 \times_2 \bm{U}_2 \times_3 \bm{U}_3 \right)_{ijk}}_{\text{MLSVD (Dual)}},
  \label{eq:score-tensor}
\end{equation}
which costs $\mathcal{O}(N^3)$ flops. The primal optimization problem seeks weights
$\bm{W}_d \in \mathbb{R}^{M \times R}$ for a given core $\tens{S} \in \mathbb{R}^{R \times R \times R}$ and costs $\mathcal{O}(NM^2)$. In terms of
projection scores $\bm{E}_d \in \mathbb{R}^{N_d \times R}$ and dual
variables $\bm{U}_d \in \mathbb{R}^{N_d \times R}$, the two
representations are
\begin{equation}
  \text{Primal: }
  \begin{aligned}
    \bm{E}_1 &= \bm{\Phi}_1 \bm{C}_{(1)}
      (\bm{W}_3 \otimes \bm{W}_2) \bm{S}_{(1)}^{\top},
  \end{aligned}
  \quad
  \text{Dual: }
  \begin{aligned}
    \bm{E}_1 &= \bm{K}_{(1)}
      (\bm{U}_3 \otimes \bm{U}_2) \bm{S}_{(1)}^{\top},
  \end{aligned}
  \label{eq:primal-dual-tri}
\end{equation}
and $\bm{E}_2,\bm{E}_3$ follow similarly. At the optimum, the $\bm{U}_d$ are the factor matrices
in~\eqref{eq:score-tensor} and $\bm{W}_d = \bm{\Phi}_d^{\top} \bm{U}_d$. If one were to instead define $\bm{W}_d := \bm{\Phi}_d^{\top} \bm{U}_d$, the link between the primal and dual projection scores holds for any $\bm{U}_d$.

\paragraph{Setting.}
Each modality $d$ is encoded as its own stream of tokens
$\bm{X}_d \in \mathbb{R}^{N_d \times M}$. As in standard attention, our block
runs $H$ heads of size $m = M/H$ in parallel. The
features of a single head are $\bm{\Phi}_d = \psi(\bm{X}_d \bm{W}^{\phi}_d) \in \mathbb{R}^{N_d \times m}$,
with learnable $\bm{W}^{\phi}_d \in \mathbb{R}^{M \times m}$ and $\psi$ the
row-wise $\ell_2$ normalisation of~\cite{chen2023primal}, so that \eqref{eq:score-tensor} and \eqref{eq:primal-dual-tri} apply per head with $M$ replaced by $m$.

\paragraph{Primal block.}
We fix $\tens{C}$ to be superdiagonal with unit entries, so that~\eqref{eq:score-tensor}
is a softmax-free trilinear product, and parameterise $\tens{S}=\tens{C}\times_1\bm{G}_1^{\top}\times_2\bm{G}_2^{\top}
\times_3\bm{G}_3^{\top}$ with $\bm{G}_d\in\mathbb{R}^{m \times R}$, resulting in a total of $3mR$
parameters per head instead of $R^3$~\cite{wesel2024kernelizable}. Since $\bm{C}_{(d)}(\bm{A} \otimes
\bm{B})\bm{C}_{(d)}^{\top} = \bm{A} \odot \bm{B}$ for superdiagonal
$\tens{C}$, the primal output of stream $d$ becomes
\begin{equation}
  \bm{E}_d
  = \bm{\Phi}_d \bm{C}_{(d)} (\bm{W}_f \otimes \bm{W}_e)\,
    \bm{S}_{(d)}^{\top}
  = \bm{\Phi}_d (\bm{B}_f \odot \bm{B}_e)\, \bm{G}_d,
  \qquad \bm{B}_d := \bm{W}_d \bm{G}_d^{\top},
  \label{eq:primal-op}
\end{equation}
with $\{d, e, f\} = \{1, 2, 3\}$, $e < f$: each stream $\bm{\Phi}_d$ contracts against the \emph{stream summaries} $\bm{B}_f,\bm{B}_e \in \mathbb{R}^{m \times m}$ of the other two, so neither $\tens{K}$
nor $\tens{C}$ are formed, the cost is linear in $N$, and streams need neither
equal length nor token alignment. As in linear
attention~\cite{katharopoulos2020transformers}, dropping the softmax permits
this reassociation; the primal-dual view decides the structure. After projecting $\bm{E}_d$ back to $\mathbb{R}^{N_d \times m}$ with a learned projection $\bm{W}^p_d \in \mathbb{R}^{R \times m}$ and
merging heads, the result replaces self-attention in a per-stream pre-norm
transformer block.

\paragraph{Coupling requires data-dependent weights.}
With learnable $\bm{W}_d$ and $\bm{G}_d$, the output of the stream is constant with respect to other modalities: $\partial \bm{E}_j / \partial \bm{X}_k = 0$ for $j\neq k, \ j,k \in \{ 1,2,3\}$ and no fusion occurs. We therefore introduce data-dependent weights
similar as in~\cite{chen2023primal}, applied per mode,
\begin{equation}
  \bm{W}_{d\mid\bm{X}} := \bm{\Phi}_d^{\top}
  \mathrm{softmax}_N\!\bigl(\tau_d\, \bm{\Phi}_d \bm{P}_d\bigr),
  \qquad \bm{P}_d \in \mathbb{R}^{m \times R},
  \label{eq:content}
\end{equation}
with learnable temperature $\tau_d$ and $\ell_2$-normalised columns. Each
column pools stream $d$ along a content-addressed direction, with a
parameter count independent of $N$. Linear pooling
$\bm{\Phi}_d^{\top}\bm{A}_d$, with $\bm{A}_d \in \mathbb{R}^{N_d \times R}$, serves as a baseline.

\paragraph{Input-independent cores are sufficient to represent trilinear coupling.}

Coupling alone does not make our block trilinear. Consider linear pooling
$\bm{W}_d|_{\bm{X}} = \bm{\Phi}_d^\top\bm{A}_d$. Choosing
$\bm{G}_d = \bm{W}_d|_{\bm{X}}$, as in the KMLSVD dual
solution~\cite{wesel2024kernelizable}, gives
\begin{equation*}
\bm{E}_d = \bm{\Phi}_d\big((\bm{\Phi}_f^\top\bm{A}_f\bm{A}_f^\top\bm{\Phi}_f)
\odot(\bm{\Phi}_e^\top\bm{A}_e\bm{A}_e^\top\bm{\Phi}_e)\big)
\bm{\Phi}_d^\top\bm{A}_d,
\end{equation*}
which is quadratic in each stream $\bm{\Phi}_k$. With $\bm{G}_d$ a learnable
parameter instead,
\begin{equation*}
\bm{E}_d = \bm{\Phi}_d\big((\bm{\Phi}_f^\top\bm{A}_f\bm{G}_f^\top)
\odot(\bm{\Phi}_e^\top\bm{A}_e\bm{G}_e^\top)\big)\bm{G}_d,
\end{equation*}
which is linear in each stream, i.e.\ trilinear. Under softmax
pooling~\eqref{eq:content} both statements hold only approximately, but
Table~\ref{tab:synthetic} shows that this suffices: the $\bm{G}_d=\bm{W}_{d\mid\bm{X}}$ core performs the same as random guessing on a three-way synthetic task, whereas the learnable core with softmax pooling \eqref{eq:content} scores greater than $90 \%$ accuracy on the same task, on par with linear pooling $\bm{W}_{d\mid\bm{X}}= \bm{\Phi}_d^\top \bm{A}_d$.



\paragraph{Connection to LMF.}
From LMF's perspective~\cite{liu2018efficient}, \eqref{eq:primal-op} is a low-rank
trilinear fusion applied per token, with the token feature $\bm{\phi}_{d,i}$
as encoder of the querying stream and the softmax-pooled summaries
\eqref{eq:content} as encoders of the other two; LMF itself fuses one pooled
vector per modality.

\paragraph{Computational and memory cost.}
Per head, pooling~\eqref{eq:content} costs $\mathcal{O}(NmR)$, the
summaries $\mathcal{O}(m^2R)$, and the
contraction~\eqref{eq:primal-op} $\mathcal{O}(Nm(m+R))$. A fusion
operation over $H$ heads and three streams therefore costs
$\mathcal{O}(NM(m+R))$ time and $\mathcal{O}(NH(m+R))$ memory, versus
$\mathcal{O}(N^2M)$ time for pairwise attention and
$\mathcal{O}(N^3M)$ time and $\mathcal{O}(N^3)$ memory for the explicit
score tensor. We consider $R = m$, so our cost is $\mathcal{O}(NMm)$ in time
and $\mathcal{O}(NM)$ in memory. The advantage over pairwise attention
grows as $N/m$, diluted at small $N$ by the $\mathcal{O}(NM^2)$ input
and output projections that all blocks share. In Section~\ref{sec:ben} ($M{=}60$, $H{=}6$,
$R{=}m{=}10$) a fusion operation needs $6.6\times$ fewer FLOPs than MulT's
pairwise cross-attention when $N{=}500$, the longest CMU-MOSEI stream, and
$48\times$ fewer when $N{=}4000$ (closed forms, checked against PyTorch's
FLOP counter). Measured at batch 32 on a 24\,GiB device with synthetic
sequences, the fusion stage peaks at $0.84$\,GiB against $7.3$\,GiB for
MulT's when $N{=}500$, and MulT's exhausts memory at $N\approx 900$. The
explicit score tensor, using one float32 per sample as
in~\cite{sun2023tensorformer}, exhausts memory at $N\approx586$; while our
block can handle $N\approx 1.4\times10^{4}$.

\section{Experiments}
\label{sec:experiments}
All experiments can be reproduced with the implementation available online at
\url{https://github.com/tomlijding/trimodal-primal-attention}. 
\subsection{TriParity: synthetic tasks of controlled interaction order}
\label{sec:synthetic}

\paragraph{Setup} Each sample draws one latent vector $\bm{u}_d \sim \mathcal{N}(\bm{0}, \bm{I}_8)$ per stream and stream $d$ consists of
$N{=}16$ noisy copies,
$\bm{X}_d = \begin{bmatrix} \bm{x}_{d,1}, \dots, \bm{x}_{d,16}\end{bmatrix}$, $\bm{x}_{d,i} = \bm{M}_d \bm{u}_d + \bm{\varepsilon}_{d,i}$, with
$\bm{\varepsilon}_{d,i} \sim \mathcal{N}(\bm{0}, 0.25\,\bm{I}_{64})$ and fixed
random $\bm{M}_d$. The order-$k$ target is
$y_k = \operatorname{sign} e_k(p_1,p_2,p_3)$, with $e_k$ the degree-$k$
elementary symmetric polynomial, and $p_d = \bm{a}_d^{\top}\bm{u}_d$ for fixed unit
$\bm{a}_d$, so all three streams matter at every
order. Order 3, $y_3 = \operatorname{sign}(p_1p_2p_3)$, is a three-way
parity, the continuous analogue of trimodal
XOR~\cite{saporta2024contrasting}, and is independent of any two streams;
orders 1 and 2 are its additive and pairwise controls. Tokens are
zero-mean, so negating $\bm{u}_d$ negates $\bm{\Phi}_d$, as the evenness
argument of Section~\ref{sec:method} assumes. Every token of a stream
carries the same latent vector, so the task isolates interaction order and does
not test token selection. Each mechanism is a single fusion layer at width
$M{=}64$ with mean pooling and a linear head; our block uses $H{=}4$,
$R{=}m{=}16$. All models are trained for 3000 Adam steps on 20k samples and tested on 5k.

\begin{table}[t]
\centering
\caption{Held-out accuracy by interaction order,
mean of 3 seeds ($\sigma \le 0.012$). Cost: memory and computation growth of one fusion operation
with $N$. Tokens: fusion output differs per token. ``--'': not
applicable. Best (w/o ablations) in \textbf{bold}, second-best \underline{underlined}.}
\label{tab:synthetic}
\footnotesize
\setlength{\tabcolsep}{3.5pt}
\begin{tabular}{@{}clrccrrr@{}}
\toprule
& Mechanism & Params & Cost & Tokens & Additive & Pairwise & Three-way\\
\midrule
\multirow{5}{*}{\rotatebox[origin=c]{90}{\scriptsize Comparison}}
& Late fusion           & 47k  & --    &  \texttimes          & \textbf{0.981} & 0.554 & 0.505 \\
& LMF on pooled tokens  & 125k & $N$   & \texttimes           & 0.970 & \textbf{0.957} & 0.927 \\
& TensorFormer          & 138k & $N^3$ & \texttimes       & 0.973 & 0.913 & \underline{0.930} \\
& MMT & 62k & $N$ & \checkmark & \underline{0.976} & 0.560 & 0.505\\
& MulT  & 100k & $N^2$ & \checkmark & 0.955 & 0.510 & 0.502 \\
& Concat self-att.      & 50k  & $N^2$ & \checkmark & 0.953 & 0.925 & 0.876 \\

\midrule
& \textbf{Primal block (ours)} & 132k & $N$ & \checkmark & 0.962 & \underline{0.946} & \textbf{0.935} \\
\midrule
\multirow{3}{*}[1.5pt]{\rotatebox[origin=c]{90}{\scriptsize Ablation}}
& Lin. pooling ($\bm{W}_d|_{\bm{X}} = \bm{\Phi}_d^\top\bm{A}_d$)            & 132k & $N$ & \checkmark & 0.939 & 0.927 & 0.932 \\
& $\bm{W}_d|_{\bm{X}}$ core ($\bm{G}_d = \bm{W}_d|_{\bm{X}}$)                & 129k & $N$ & \checkmark & 0.960 & 0.907 & 0.508 \\
& Static $\bm{W}_d$         & 129k & $N$ & \checkmark & 0.976 & 0.545 & 0.502 \\
\bottomrule
\end{tabular}
\end{table}  

\paragraph{Results.}
Table~\ref{tab:synthetic} confirms the analysis of
Section~\ref{sec:method}. With static weights the streams never interact
and our block is unable to learn pairwise or three-way interaction, similar to late fusion. With a core dependent on the streams, the block is unable to learn three-way interaction. With linear pooling the block performs on par with the Primal-Block, but the learnable parameters in $\bm{A}$ must scale with $N$.
Among the other mechanisms, MMT and a single MulT layer perform no better than late fusion
at both the pairwise and the three-way order; for MMT this is expected,
since each of its outputs is linear in its own stream only. Concatenated
self-attention reaches $0.876$ through its softmax and MLP, and LMF and
TensorFormer $0.927$ and $0.930$ on one pooled vector per modality, the
latter at $\mathcal{O}(N^3)$ cost. LMF's score is expected: every token of
a stream carries the same latent vector, so mean pooling recovers what softmax
pooling does. Among mechanisms that solve order~3 in one layer with
token-level outputs, only the primal block is linear in~$N$.


\subsection{Real-world benchmark}
\label{sec:ben}

\paragraph{Setup.}
We use CMU-MOSEI~\cite{zadeh2018multimodal}, sentiment regression from
text, audio and vision, with the unaligned features and splits of
MMSA~\cite{mao2022msena} (frozen BERT text; 50 text tokens, up to 500
audio and vision frames). To isolate the fusion operator we replace only
the cross-modal stage of MulT~\cite{tsai2019multimodal} in the MMSA
implementation: four of our blocks acting on the three streams jointly
($M{=}60$, $R{=}m{=}10$, $H=6$) take the place of its six pairwise
cross-attention transformers. Everything else follows MulT's published
configuration, except that all arms use batch 32. LMF is MMSA's
reference implementation and keeps its own front end. We omit MMT and TensorFormer, whose published results rely on fine-tuned
BERT features. We report test metrics at the best-validation epoch over five seeds.

\newcommand{\sd}[1]{{\scriptsize$\pm$#1}}


\renewcommand{\sd}[1]{_{\pm#1}}

\begin{table}[t]
\centering
\caption{Test results on CMU-MOSEI, mean$_{\pm\text{SD}}$ over 5 seeds.
MulT w/o fusion and the primal block replace the cross-modal stage inside
the MulT skeleton.}
\label{tab:msa}
\footnotesize
\setlength{\tabcolsep}{2pt}
\begin{tabular}{@{}lccccccc@{}}
\toprule
 & & & \multicolumn{2}{c}{Acc-2 $\uparrow$} & \multicolumn{2}{c}{F1 $\uparrow$} & \\
\cmidrule(lr){4-5}\cmidrule(lr){6-7}
Model & MAE $\downarrow$ & Corr $\uparrow$ & neg/non & neg/pos & neg/non & neg/pos & Acc-7 $\uparrow$ \\
\midrule
LMF \cite{liu2018efficient}    & $0.563\sd{.003}$ & $0.732\sd{.003}$ & $80.4\sd{0.7}$ & $83.8\sd{0.4}$ & $80.8\sd{0.6}$ & $83.7\sd{0.5}$ & $52.2\sd{0.4}$ \\
MulT \cite{tsai2019multimodal} & $0.556\sd{.003}$ & $0.738\sd{.004}$ & $80.2\sd{2.2}$ & $84.0\sd{0.5}$ & $80.7\sd{1.9}$ & $83.9\sd{0.5}$ & $53.2\sd{0.3}$ \\
MulT w/o fusion                & $0.561\sd{.005}$ & $0.733\sd{.006}$ & $81.1\sd{1.1}$ & $84.3\sd{0.3}$ & $81.4\sd{0.9}$ & $84.1\sd{0.4}$ & $52.9\sd{0.6}$ \\
Primal block (ours)            & $0.558\sd{.003}$ & $0.737\sd{.004}$ & $79.5\sd{1.1}$ & $83.8\sd{0.5}$ & $80.1\sd{1.0}$ & $83.8\sd{0.5}$ & $53.3\sd{0.3}$ \\
\bottomrule
\end{tabular}
\end{table}

\paragraph{Results.}
Results are given in Table \ref{tab:msa}. On MOSEI our block is indistinguishable from MulT (paired $t$-test over
seeds: MAE $p{=}0.23$, Acc-2 $p{=}0.69$), and so is MulT with its fusion
removed: with these features MOSEI does not measurably reward cross-modal
fusion, so neither MulT nor our block gains on it. The memory advantage of
Section~\ref{sec:method} concerns the fusion stage only:
self-attention after fusion in later layers, retains a $O(N^2)$ memory cost.

\section{Conclusion}\label{sec:conclusion}

We derived a trimodal attention block from the primal KMLSVD whose
compute and memory costs are linear in $N$. Data-dependent weights and an
input-independent core suffice for it to represent three-way interactions. On CMU-MOSEI the block matches MulT,
as does MulT without its fusion stage, so this benchmark is not suitable to differentiate different fusion blocks. One dataset that can reward the block needs three-way structure,
token-level information and large $N$:
Symile-M3~\cite{saporta2024contrasting}
is a candidate. Our
block extends to $D$ modalities as a Hadamard product of $D{-}1$ stream
summaries at cost linear in $N$ and $D$, while the explicit score grows
as $N^D$.


\begin{footnotesize}

\printbibliography

\end{footnotesize}


\end{document}